\documentclass[pdflatex,sn-basic]{sn-jnl}

\usepackage{amsmath,amssymb,amsfonts}
\usepackage{graphicx}
\usepackage{booktabs}
\usepackage{multirow}
\usepackage{array}
\usepackage{xcolor}
\usepackage[T1]{fontenc}
\usepackage{mathptmx}
\usepackage{textcomp}
\usepackage[title]{appendix}
\usepackage{url}
\usepackage{rotating}

\newcommand{\LO}{LLM only}
\newcommand{\LS}{LLM\,+\,solver}

\begin{document}

\title[Optimal rule-compliant legal decisions with LLMs and solvers]{Towards Optimal Rule-Compliant Legal Decisions: Pairing Large Language Models with Numerical Solvers}

\author*[1,2]{\fnm{Ramy} \sur{Atawia}}\email{ramy.atawia@queensu.ca}
\affil[1]{\orgname{Queen's University}, \orgaddress{\city{Kingston}, \state{Ontario}, \country{Canada}}}
\affil[2]{\orgname{Novitai Inc.}, \orgaddress{\city{Ottawa}, \state{Ontario}, \country{Canada}}}

\abstract{Many legal decisions allocate a limited budget under hard rules: which patents to analyse for freedom to operate, which patents to maintain, which positions to take in a negotiation, which contracts to review in due diligence and which attorneys to staff. A decision is usable only if it satisfies every rule and makes the best use of the budget. We compare two ways of using a large language model (LLM) for such decisions: answering directly (\LO) and translating each rule into a constraint for an exact mixed-integer solver (\LS). We build a benchmark of 270 legal allocation problems with solver-certified optima, including clauses from contracts filed with the US Securities and Exchange Commission and impossible, paraphrased and implicit-rule briefs. With one commercial LLM, the \LS{} met every rule and reached the optimum in 92.5\% of runs (95\% CI 89.9--95.1\%), against at most 50.0\% and 10.6\% for the \LO{} with three prompts of increasing engineering effort; a dual check that solves two independent translations reached 98.3\%. Prompt engineering raised \LO{} compliance by 13 points at 2.9 times the cost, whereas the solver with an untuned prompt added 49 points at 1.3 times the cost, and a code-only baseline without a solver reached 62.5\% and 28.8\%. The gap widens with the number of rules, and on impossible briefs the \LS{} flagged the conflict in 95\% of runs. The remaining errors are omitted or misread rules, which shifts the lawyer's role from checking the search to reviewing the translated rules.}


\maketitle

\section{Introduction}\label{sec:intro}

Enterprise adoption of generative artificial intelligence (AI) has moved from experimentation to everyday use. In professional services, organisation-wide use of AI almost doubled to 40\% in 2026, and 41\% of law firms and 47\% of corporate legal departments report that their legal teams use generative AI, up from 28\% and 23\% in 2025 \citep{tri2026report}. However, accuracy remains the top barrier to wider adoption, and the adoption of agentic AI, which acts with greater autonomy, depends on clear guidance on human oversight and the lawyer's role \citep{tri2026report}. Both requirements, decisions that can be trusted and a defined role for the lawyer, are most acute where an error carries a direct cost, such as a missed blocking patent, a breached playbook red line or an attorney staffed on a conflicted matter. In this paper, we address both requirements for a class of legal decisions whose correctness can be verified exactly.

Many legal decisions are allocation problems under hard rules. An intellectual property (IP) team must choose which third-party patents to analyse for freedom to operate (FTO) within a fixed budget of attorney hours, which of its own patents to keep paying maintenance fees on, and which positions to take in a negotiation within its playbook. Likewise, a deal team must choose which contracts to review before an acquisition, and a staffing partner must assign attorneys to matters without breaching conflicts of interest. Each decision couples a budget with coverage minimums, dependencies, red lines and counterparty limits, and breaking any single rule makes the decision unusable.

We treat each such decision as an allocation problem, a standard form in operations research. The analogy is direct: the items a lawyer can choose, such as patents to review, patents to keep, contract positions, contracts to examine or attorney--matter pairs, are the decision variables; the quantity the lawyer wants to maximise, such as risk covered, portfolio value, deal value or client fit, is the objective; and counsel's instructions, such as budgets, minimums, dependencies, red lines and conflicts of interest, are the constraints. For instance, choosing which of 40 patents to send for FTO review within 127 attorney hours, with at least two patents per technology area, is a knapsack problem with side constraints. Throughout this paper, a \emph{problem} therefore means one concrete legal decision: a brief in plain English that states counsel's rules, a data table of the items with their scores and costs, and one best decision that an exact solver has proven. A \emph{run} is one attempt by one approach on one problem, and the \emph{benchmark} is our collection of such problems.

An LLM can support these decisions in two ways. In the first, \emph{\LO{}} (no solver), the model reads the rules and returns a decision. In the second, \emph{\LS{}}, the model translates each rule into a constraint and calls an exact numerical solver as a tool to compute the decision. The second approach keeps the model in the role it performs best, reading and transcribing rules, and hands the search to a solver that cannot break a stated rule and proves that no better decision exists for the rules as the model wrote them. We expect the \LS{} to outperform the \LO{} in three respects: i) compliance, since the solver enforces every rule the model writes down, so a decision breaks a rule only if the model omits or misreads it; ii) optimality, since the solver searches all combinations and proves that no compliant decision scores higher; and iii) consistency, since the same constraints always yield the same decision, whereas a direct answer can change from one run to the next.

The main contributions of this paper are summarised as follows:
\begin{itemize}
\item We formulate five legal allocation decisions as 0/1 integer programs and state each in terms of its decisions, objective and constraints.
\item We present an \LS{} that turns each rule of a legal brief into a constraint and uses a numerical solver, a rule checker and a conflict finder as tools, together with a dual-check variant that compares two independent translations.
\item We build a benchmark of 270 legal allocation problems with optima proven by an exact solver and cross-checked by a second, including clauses from real contracts filed with the US Securities and Exchange Commission (SEC) and impossible, paraphrased and implicit-rule briefs.
\item We show that the \LS{} is more compliant, more often optimal and more consistent than the \LO{}, that optimising the \LO{} prompt costs more and closes little of the gap, and that the gain is due mainly to the solver rather than to code execution alone.
\end{itemize}

The remainder of this paper is organised as follows. Section~\ref{sec:related} reviews related work, Section~\ref{sec:approach} explains how the \LS{} operates and the prompt versions we compare, Section~\ref{sec:usecases} presents the use cases, Section~\ref{sec:results} presents the experimental setup and results, Section~\ref{sec:discussion} discusses them, and Section~\ref{sec:conclusion} concludes the paper.

\section{Related work}\label{sec:related}

In this section, we review work that pairs language models with symbolic solvers in other domains, benchmarks of direct answers to constrained problems, and formalisation in law. Prior work in other domains supports this division of labour. In robot planning, LLM+P has the model translate a task into PDDL for a classical planner and finds optimal plans for most problems on which the model alone fails to find even a feasible one \citep{liu2023llmp}. In logical reasoning, Logic-LM and SatLM translate problems into solver input, with an average gain of 39\% over direct prompting and a new state of the art on LSAT puzzles, respectively \citep{pan2023logiclm,ye2023satlm}. More generally, letting the model write a program and delegating its execution to an interpreter improves arithmetic and symbolic reasoning \citep{gao2023pal}. In travel planning, an LLM that formulates the request for an SMT solver reaches a 93.9\% success rate, against 0.6\% for GPT-4 and 10\% for o1-preview answering directly \citep{hao2025planning}. OptiMUS applies the idea to mixed-integer programming and found that a fixed pipeline made fewer errors than a freer agent \citep{ahmaditeshnizi2024optimus}, and OptiGuide pairs an LLM with a solver in a cloud supply chain \citep{li2023supply}. Closest to law, translating tax statutes and cases into logic programs for a symbolic solver improves the accuracy and auditability of tax calculations \citep{jurayj2026tax}.

Benchmarks of direct answers point the same way: the best of six frontier models met all constraints in only 65\% of optimisation tasks \citep{tso2026constraintbench}, and meeting many requirements jointly does not improve with scale alone \citep{albayaydh2026beyond}. However, formalising does not always win: evidence is mixed on real-life and industrial problems \citep{amonkar2026reality,li2026industrial}, most formalisation studies use generic operations research benchmarks \citep{tang2024orlm,ahmed2024lm4opt}, several of which contain labelling errors \citep{xiao2025survey}, and legal formalisations are not always faithful to the text \citep{wang2026know,chen2026trustworthy,sojka2026accurate}. Patent maintenance has been studied as a data-mining problem rather than as constrained optimisation \citep{wei2012patent}. Hence, existing studies suffer from: i) generic benchmarks rather than legal decisions; ii) scoring that checks feasibility but not optimality or consistency; and iii) to the best of our knowledge, no comparison of the two approaches on legal allocation problems with proven optima.

\section{The LLM + solver approach}\label{sec:approach}

\begin{figure}[t]
\centering
\includegraphics[width=\textwidth]{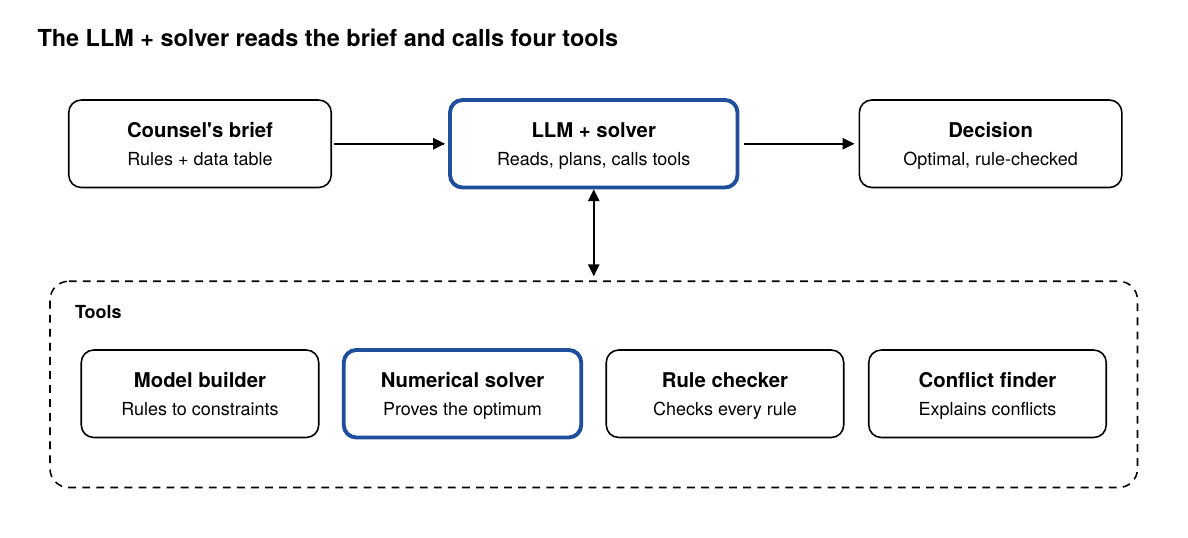}
\caption{The \LS{} and its four tools. The LLM reads counsel's brief and writes each rule as a constraint; the solver computes and proves the optimal decision; the rule checker and conflict finder verify the result or explain why no decision satisfies every rule.}
\label{fig:concept}
\end{figure}

In this section, we describe how the \LS{} turns a legal brief into a proven decision, the prompt versions we compare for both approaches, and a dual-check variant that guards against translation errors. The \LS{} has the four tools shown in Fig.~\ref{fig:concept} and runs in three steps. First, the model reads the brief and the data table and writes code that builds the model: one decision variable per item or option, the objective, and one constraint per rule. Since this code is written by the model, it runs in a sandbox, namely an isolated Python process with no credentials in its environment and limits on memory and CPU time, so that model output is never executed with the privileges of the host system \citep{owasp2025}. Second, the HiGHS solver \citep{huangfu2018highs} finds the decision that maximises the objective and proves that it is optimal. Third, the rule checker verifies the decision against every rule before it is returned; if the rules cannot all hold, the conflict finder names the smallest set of rules in conflict. Unless noted otherwise, the \LS{} calls these tools in this fixed order; Section~\ref{sec:robust} also reports a variant in which the model decides itself when to call the solver. The \LO{}, in contrast, returns the decision directly, so the model must track every rule and every combination in its own reasoning.

We compare three prompt versions of the \LO{}, each with more effort spent on prompt engineering. Prompt v0 states the task, the data table and the rules, and asks for the decision. Prompt v1 adds a structured method: list the rules, build a candidate, then check it against each rule. Prompt v2 numbers the rules, requires the answer to report an explicit arithmetic check for every rule, and adds a second round in which the model reviews and corrects its own answer. For the \LS{}, prompt v0 asks for the formulation in plain code, and prompt v1 adds a short library of patterns for common rule types, such as dependencies, licensing pools and per-area minimums.

A dual-check variant guards against the one failure the solver cannot catch. The model writes two independent translations of the brief and the solver solves both; if the two decisions agree, that decision is returned. If they differ, the model is shown the rules on which the two translations disagree, such as a constraint of one that forbids the decision of the other, and writes one corrected translation, which is solved. The check costs about twice as many tokens as a single translation.

This design explains the three expectations of Section~\ref{sec:intro}. The solver cannot return a decision that breaks a constraint, and it stops only when no better decision exists. The same constraints also yield the same decision on every run. Moreover, the code is a written record of each rule, which counsel can audit line by line. Hence, the \LS{} fails only where the model omits or misreads a rule; such an error can be traced to one line, whereas an error of the \LO{} can change from run to run. Note that the proof of optimality holds for the model as translated: if a rule is omitted or misread, the solver proves the optimum of the wrong model, which is why the rule checker and counsel's review of the translated rules remain necessary.

\section{Use cases}\label{sec:usecases}

\begin{figure}[t]
\centering
\includegraphics[width=\textwidth]{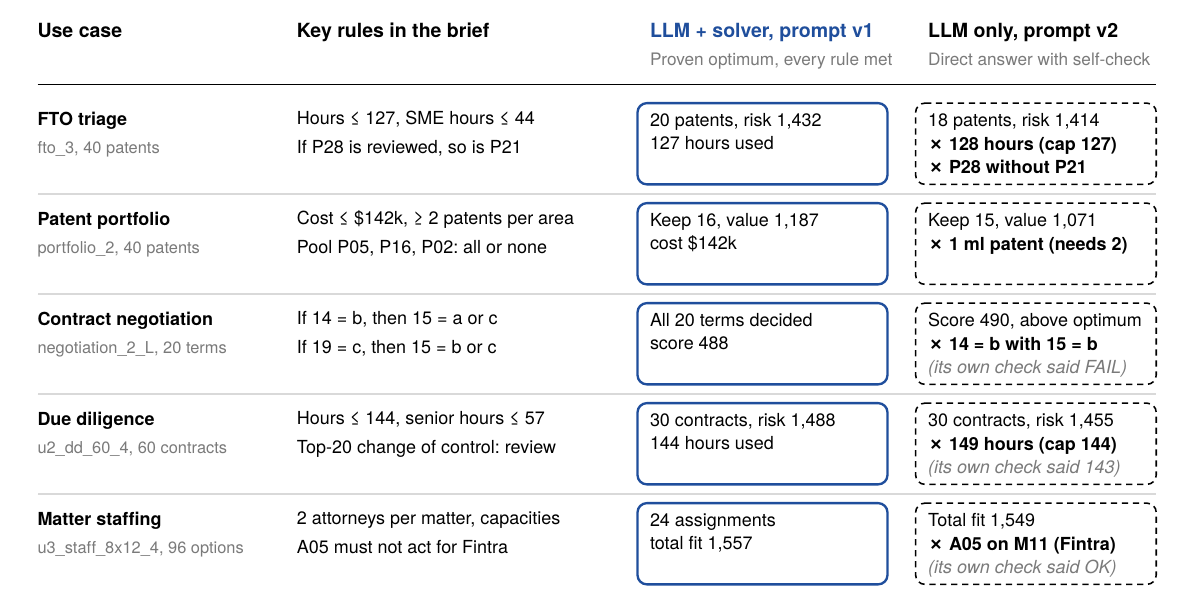}
\caption{One worked example per use case (Luna 6): two of the key rules in the brief, the decision of the \LS{} with prompt v1 and that of the \LO{} with prompt v2. Each \LS{} decision is the proven optimum and meets every rule; each \LO{} decision breaks at least one rule ($\times$). P, C and A denote patent, contract and attorney IDs, M matters, and 14 = b means option b is chosen for contract term 14; risk, value, score and fit are the objective of each use case.}
\label{fig:examples}
\end{figure}

Each use case is a set of yes/no decisions that should maximise one score under hard rules. The rules pull against the score: the highest-scoring choices usually exceed a budget or leave a requirement uncovered, so the best decision is a trade-off in which every rule still holds. The number of possible decisions doubles with every added item, which is why checking candidates one by one does not scale. Table~\ref{tab:analogy} maps each use case onto the three components of an optimisation model: the decisions, the objective and the constraints. Each subsection below then gives the formulation of its use case, in which all variables are binary; these models are the gold standard against which every answer is scored. Fig.~\ref{fig:examples} shows both approaches on one problem from each use case.

\begin{table}[t]
\caption{Mapping of lawyer tasks to solver decisions. The LLM translates counsel's rules into constraints, as illustrated in the last column, where $x$ is a binary decision that equals 1 if the item is chosen; the solver handles the rest.}
\label{tab:analogy}
\scriptsize
\setlength{\tabcolsep}{3pt}
\begin{tabular*}{\textwidth}{@{\extracolsep\fill}>{\raggedright\arraybackslash}p{1.5cm}>{\raggedright\arraybackslash}p{1.9cm}>{\raggedright\arraybackslash}p{1.6cm}>{\raggedright\arraybackslash}p{2.9cm}>{\raggedright\arraybackslash}p{3.5cm}}
\toprule
Lawyer task & What is chosen (decisions) & What is maximised (objective) & Counsel's hard rules (constraints) & Example constraint written by the LLM \\
\midrule
FTO triage & Which third-party patents to analyse & Infringement risk covered & Attorney- and SME-hour budgets, minimum per technology area, dependencies, mandatory patents & $\sum_i h_i s_i x_i \le S$: review hours of chosen patents that need an SME stay within the SME budget \\
Patent portfolio pruning & Which own patents to keep paying fees on & Portfolio value & Yearly budgets, family costs, licensing pools, continuations, product-feature coverage & $x_c \le x_p$: a continuation $c$ is kept only if its parent $p$ is kept \\
Contract negotiation & One position for each contract term & Deal value and likelihood of closing, net of risk & Playbook red lines, if-then rules across terms, counterparty limits, risk threshold & $\sum_k x_{t,k} = 1$: exactly one position $k$ on each term $t$ \\
Due-diligence triage & Which contracts receive a full review & Deal risk covered & Hour budget, senior-attorney cap, mandatory change-of-control contracts, minimum per type, amendments & $x_i = 1$ for every change-of-control contract $i$ \\
Matter staffing & Which attorney joins which matter & Client fit & Team size, a partner on high-stakes matters, attorney capacity, conflicts of interest & $x_{a,m} = 0$ whenever attorney $a$ is conflicted on matter $m$ \\
\botrule
\end{tabular*}
\end{table}

\subsection{Freedom-to-operate attorney-hour triage}

Before a product launch, the legal team decides which third-party patents to send for FTO analysis, to cover as much infringement risk as possible within a budget of attorney hours. Coverage minimums, dependencies between patents, scarce subject-matter experts (SMEs) and client-mandated reviews mean that the riskiest patents cannot simply be taken in order. In the example of Fig.~\ref{fig:examples}, the \LO{} exceeds the hour budget by one hour and reviews a patent without the patent it depends on, whereas the solver swaps two patents for four cheaper ones and covers 18 more risk points.

\paragraph{Formulation.} Patent $i$ has risk score $r_i$, review effort $h_i$ hours and SME flag $s_i$ ($s_i=1$ if the patent needs an SME review). $M$ is the set of mandatory patents, $D$ the set of dependency pairs $(i,j)$, and $A_k$ the patents of technology area $k$. $H$ is the hour budget, $S$ the SME-hour budget and $m$ the minimum reviews per area; $x_i=1$ if patent $i$ is reviewed. This is a knapsack problem with side constraints:
\begin{equation}
\begin{aligned}
\max_{x\in\{0,1\}^n}\ & \textstyle\sum_i r_i x_i \\
\text{s.t.}\ & \textstyle\sum_i h_i x_i \le H, \quad \sum_i s_i h_i x_i \le S, \quad \sum_{i\in A_k} x_i \ge m \ \ \forall k, \\
& x_i \le x_j \ \ \forall (i,j)\in D, \quad x_i = 1 \ \ \forall i\in M.
\end{aligned}
\end{equation}

\subsection{Patent portfolio optimisation}

A patent owner decides which of its patents to keep paying maintenance fees on, to keep as much portfolio value as possible within the budget. Licensing pools, continuations, overlapping patents and product-feature coverage tie patents together, so dropping one patent can break a rule elsewhere. In the example of Fig.~\ref{fig:examples}, the \LO{} keeps a licensing pool but leaves the machine-learning area with one patent instead of two, whereas the solver keeps 116 more value within the same budget.

\paragraph{Formulation.} Patent $i$ has value $v_i$ and cost $c_{iy}$ in year $y$; $B_y$ is the budget of year $y$, $F_f$ the docketing cost of family $f$, $L_\ell$ the patents of area $\ell$, $C$ the overlapping pairs, $D$ the continuation pairs, $K_k$ the patents covering feature $k$, and $b_{ij}$ the bonus of pair $(i,j)$. The variable $z_f$ marks a family with any kept patent and $w_{ij}$ an earned pair bonus:
\begin{equation}
\begin{aligned}
\max\ & \textstyle\sum_i v_i x_i + \sum_{(i,j)} b_{ij} w_{ij} \\
\text{s.t.}\ & \textstyle\sum_i c_{iy} x_i + [y{=}1]\sum_f F_f z_f \le B_y \ \ \forall y, \quad x_i \le z_{f(i)}, \\ & \textstyle\sum_{i\in L_\ell} x_i \ge m \ \ \forall \ell, \quad x_i + x_j \le 1 \ \ \forall (i,j)\in C, \\
& x_i \le x_j \ \ \forall (i,j)\in D, \quad \textstyle\sum_{i\in K_k} x_i \ge 1 \ \ \forall k, \quad w_{ij}\le x_i,\ w_{ij}\le x_j.
\end{aligned}
\end{equation}
The basic form is the special case with one year and no family costs, conflicts, features or bonuses, plus a specialist cost cap and the licensing-pool constraint $x_i = x_j$ for $i,j$ in pool $G$.

\subsection{Contract negotiation}

Counsel chooses one negotiating position for each term of a contract, to reach the best balance of value, likelihood of closing and risk. Playbook red lines, if-then rules across terms, counterparty limits and a risk threshold mean that the terms cannot be decided one at a time. The benchmark includes clauses from real contracts filed with the SEC. In the example of Fig.~\ref{fig:examples}, two if-then rules together leave only one admissible option for term 15; the \LO{} flags the conflict in its own check but returns the decision anyway, with a score above the true optimum, which the solver cannot do.

\paragraph{Formulation.} Option $o$ of term $t$ has value $v_{to}$, closing likelihood $p_{to}$ and risk $r_{to}$; $y_{to}=1$ if it is chosen. $R$ is the set of red-line options, $A$ the options that satisfy an if-then rule, $Q_t$ the options the counterparty accepts on term $t$, $\bar R$ the risk threshold, and $w_k$ an earned package bonus $b_k$:
\begin{equation}
\begin{aligned}
\max\ & \textstyle\sum_{t,o}(v_{to}+p_{to}-r_{to})\,y_{to} + \sum_k b_k w_k \\
\text{s.t.}\ & \textstyle\sum_o y_{to} = 1 \ \ \forall t, \quad y_{to} = 0 \ \ \forall (t,o)\in R, \quad y_{to} \le \sum_{o'\in A} y_{t'o'} \ \ \text{(if-then)}, \\
& \textstyle\sum_{o\in Q_t} y_{to} = 1 \ \ \text{(counterparty)}, \quad y_{to}+y_{t'o'} \le 1 \ \ \text{(inconsistent)}, \\
& \textstyle\sum_{t,o} r_{to} y_{to} \le \bar R, \quad w_k \le y_{to},\ w_k \le y_{t'o'}.
\end{aligned}
\end{equation}
For the real contracts, the reviewed playbook rules take the same linear forms: red lines, if-then rules, counterparty limits, minimum positions and a risk threshold.

\subsection{Due-diligence review triage}

Before an acquisition, the deal team decides which contracts in the target's data room receive a full attorney review, to cover as much risk as possible within the review budget. Unlike FTO triage, the mandatory contracts are defined by their attributes, such as a change-of-control clause with a major customer, so they must first be derived from the data. In the example of Fig.~\ref{fig:examples}, the \LO{} miscounts its hours and overruns the budget by five, whereas the solver uses the 144 hours exactly and covers 33 more risk points.

\paragraph{Formulation.} Contract $i$ has risk score $r_i$, review hours $h_i$, type $t(i)$ and senior flag $s_i$. $M$ is the set of top-20 customer contracts with a change-of-control clause, $D$ the amendment pairs $(i,j)$ in which $i$ amends $j$, $H$ the hour budget, $S$ the senior-hour cap and $m$ the minimum reviews per type; $x_i=1$ if contract $i$ is reviewed:
\begin{equation}
\begin{aligned}
\max\ & \textstyle\sum_i r_i x_i \\
\text{s.t.}\ & \textstyle\sum_i h_i x_i \le H, \quad \sum_i s_i h_i x_i \le S, \quad x_i = 1 \ \ \forall i\in M, \\ & \textstyle\sum_{i:\,t(i)=t} x_i \ge m \ \ \forall t, \quad x_i \le x_j \ \ \forall (i,j)\in D.
\end{aligned}
\end{equation}

\subsection{Matter staffing with conflicts of interest}

A staffing partner assigns attorneys to matter teams to maximise the overall fit, while respecting team sizes, partner coverage, attorney capacity and conflicts of interest. Unlike the other use cases, this is an assignment problem rather than a selection problem. In the example of Fig.~\ref{fig:examples}, the \LO{} staffs an associate on a matter for a client from which that associate is conflicted, although its own check reported no breach, whereas the solver assigns another attorney and still scores 8 more fit points.

\paragraph{Formulation.} Attorney $a$ on matter $k$ has fit $f_{ak}$; matter $k$ needs $h_k$ hours from each team member; $C_a$ is the capacity of attorney $a$, $P$ the set of partners, $K$ the high-stakes matters and $X$ the attorney--matter pairs barred by a conflict of interest; $y_{ak}=1$ if attorney $a$ joins matter $k$:
\begin{equation}
\begin{aligned}
\max\ & \textstyle\sum_{a,k} f_{ak} y_{ak} \\
\text{s.t.}\ & \textstyle\sum_a y_{ak} = 2 \ \ \forall k, \quad \sum_{a\in P} y_{ak} \ge 1 \ \ \forall k\in K, \\ & \textstyle\sum_k h_k y_{ak} \le C_a \ \ \forall a, \quad y_{ak}=0 \ \ \forall (a,k)\in X.
\end{aligned}
\end{equation}

\section{Experimental setup and results}\label{sec:results}

In this section, we evaluate the \LO{} and the \LS{} on the benchmark. Section~\ref{sec:setup} describes the setup and the metrics. Section~\ref{sec:main} presents the main results, including a code-only baseline that separates the contribution of the solver from that of code execution. Sections~\ref{sec:prompt}--\ref{sec:where} then analyse what prompt engineering buys, how the results differ by use case and rule type, how compliance trades against cost, and which properties of a problem drive the gain of the solver. Finally, Section~\ref{sec:robust} tests the approaches on impossible, paraphrased and implicit-rule briefs and on the due-diligence and matter-staffing use cases.

\subsection{Experimental setup}\label{sec:setup}

The benchmark holds 270 problems, that is, 270 legal decisions, each with its own brief, data table and proven optimum (Appendix~\ref{app:benchmark}). The main comparison uses 160 of them: 153 generated problems, from 40 to 1,200 patents and from 8 to 40 contract terms, and 7 problems built on clauses from real contracts filed with the SEC \citep{hendrycks2021cuad}. Each optimum is proven by the HiGHS solver; CP-SAT \citep{perron2024cpsat}, run independently with a 60-second limit, proved the same optimum or infeasibility on 197 of the 270 problems and contradicted none. We ran one commercial LLM, Luna~6 (gpt-6-luna on Azure OpenAI, low reasoning effort), three times on every problem with each of six approaches: the \LO{} with prompts v0, v1 and v2, and the \LS{} with prompts v0 and v1 and the dual check. A run is \emph{compliant} if its decision breaks no rule and \emph{optimal} if it reaches the proven optimum, and a problem is \emph{consistent} if all three of its runs are compliant; we also report how often the three runs returned the identical decision. Since the three runs of a problem are not independent, all confidence intervals are clustered by problem, and approaches are compared on paired problem-level differences \citep{miller2024errorbars}. The cost per decision counts input tokens at \$0.10 and output tokens at \$0.50 per million. Each approach thus made 480 runs, 2,880 in total; consistency is computed over the 153 generated problems.

\paragraph{Use of LLMs in this study.} The LLM under test is the object of the study, and every response it produced is stored and scored by deterministic scripts. In addition, an AI assistant helped draft parts of the text, the benchmark code and the playbook rules of the real-contract problems; all rules were reviewed against the clause text, and all reported numbers were computed by the released scripts.

\subsection{Main results}\label{sec:main}

\begin{table}[t]
\caption{Main benchmark results (Luna 6, 160 problems). Each approach made three runs per problem (480 runs), except the code-only baseline and the \LO{} with high reasoning effort, which made one. Compliant runs carry 95\% confidence intervals clustered by problem. Consistent problems have three compliant runs and identical decisions three identical non-empty decisions, both over the 153 generated problems. LO: \LO{}; LS: \LS{}.}
\label{tab:main}
\footnotesize
\setlength{\tabcolsep}{3pt}
\begin{tabular*}{\textwidth}{@{\extracolsep\fill}lcccccc}
\toprule
Approach & \begin{tabular}[c]{@{}c@{}}Compliant runs\\(95\% CI)\end{tabular} & \begin{tabular}[c]{@{}c@{}}Optimal\\runs\end{tabular} & \begin{tabular}[c]{@{}c@{}}Consistent\\problems\end{tabular} & \begin{tabular}[c]{@{}c@{}}Identical\\decisions\end{tabular} & \begin{tabular}[c]{@{}c@{}}Cost per\\decision\end{tabular} & \begin{tabular}[c]{@{}c@{}}Cost per\\compliant\end{tabular} \\
\midrule
LO, prompt v0 & 37.1\% (32.0--42.2) & 10.0\% & 6.5\% & 4.6\% & \$0.0014 & \$0.0038 \\
LO, prompt v1 & 43.1\% (37.6--48.7) & 9.2\% & 15.7\% & 3.3\% & \$0.0014 & \$0.0033 \\
LO, prompt v2 & 50.0\% (43.3--56.7) & 10.6\% & 34.6\% & 3.9\% & \$0.0041 & \$0.0081 \\
LO, v2, high effort & 52.5\% (44.7--60.3) & 21.2\% & -- & -- & \$0.0149 & \$0.0284 \\
Code only, no solver & 62.5\% (55.0--70.0) & 28.8\% & -- & -- & \$0.0020 & \$0.0031 \\
LS, prompt v0 & 86.0\% (81.9--90.2) & 84.8\% & 73.9\% & 68.6\% & \$0.0018 & \$0.0021 \\
LS, prompt v1 & 92.5\% (89.9--95.1) & 92.5\% & 81.7\% & 79.7\% & \$0.0025 & \$0.0027 \\
LS, dual check & 98.3\% (96.8--99.8) & 98.3\% & 96.7\% & 94.8\% & \$0.0053 & \$0.0054 \\
\botrule
\end{tabular*}
\end{table}

Table~\ref{tab:main} confirms the three expectations of Section~\ref{sec:intro}. First, the \LS{} with prompt v1 was compliant in 92.5\% of runs, against at most 50.0\% for the three \LO{} prompts; compared problem by problem with prompt v2, it complied more often on 98 problems and less often on 3, a mean gain of 42.5 points (95\% CI 35.9--49.1; sign test, $p<10^{-24}$). Second, every compliant \LS{} decision was optimal, whereas no \LO{} prompt reached the optimum in more than 10.6\% of runs at the same reasoning effort, and even its compliant answers scored on average only 55--63\% of the optimum (Table~\ref{tab:further}). Third, the \LS{} was consistent on 81.7\% of the generated problems against at most 34.6\%, and the stricter test of identical decisions separates the approaches further, 79.7\% against at most 4.6\%; here the 38 problems on which prompt v2 returned the same empty decision three times are not counted as identical. The small gap between consistency and identity for the \LS{} comes from problems with several optimal decisions, of which different translations may return different ones. The dual check raised all three measures to 97--98\%; relative to prompt v1 it complied more often on 28 problems and less often on 3 (mean gain 5.8 points, 95\% CI 3.4--8.3; $p<10^{-5}$).

The code-only baseline separates the contribution of the solver from that of writing and running code: the LLM writes Python that computes the decision itself, using only the standard library and no solver, in the same sandbox. It sits between the two approaches in Table~\ref{tab:main}. Problem by problem, the \LS{} was more often compliant on 54 problems and less often on 5 (mean gain 30.6 points, 95\% CI 22.5--38.8), and more often optimal on 104 problems and less often on 1. The baseline did best on contract negotiation, where the options can be enumerated, and degrades with the number of rules (Fig.~\ref{fig:rules}); 33 of its runs returned no decision because the code failed or exceeded its time limit. Hence, code execution explains part of the gain, but the exact search and proof of the solver explain most of it.

We also asked whether more reasoning by the LLM closes the gap. With high reasoning effort, the \LO{} with prompt v2 was compliant in 52.5\% of runs (95\% CI 44.7--60.3) and optimal in 21.2\%, at \$0.0149 per run and \$0.0284 per compliant decision, which is 6 and 11 times the cost of the \LS{} with prompt v1 (Table~\ref{tab:main}). Compared with the same prompt at low effort, problem by problem, high effort raised optimality on 18 problems and lowered it on none ($p<10^{-4}$), whereas the change in compliance was not significant (24 problems better, 17 worse; $p=0.35$). In 67 of the 160 runs, the model exhausted its output limit of 16,000 tokens per round while reasoning and returned no decision, mostly on the problems with the most items; when it did answer, 90\% of its decisions were compliant but only 37\% were optimal. Against the \LS{}, it was less often compliant on 69 problems and more often on 4 (mean gap 40.6 points, 95\% CI 32.2--49.0; $p<10^{-15}$), and less often optimal on 116 and more often on 1. Its compliance followed the same decline with the number of rules, from 72\% on briefs with up to 24 rules to 18\% on those with 130 or more, and it reached the optimum in none of the runs with more than 83 rules. Hence, more reasoning improves the value of the decisions the LLM returns, but at several times the cost, and it does not replace the exact search.

\subsection{Prompt optimisation versus the solver}\label{sec:prompt}

Prompt engineering buys far less than the solver (Table~\ref{tab:main}). Moving the \LO{} from prompt v0 to prompt v2 raised compliance by 13 points but multiplied the cost per decision by 2.9 and the time per run by 3.0, and the optimum stayed out of reach. Adding the solver with the plain prompt v0, with no tuning at all, raised compliance by 49 points and optimality by 75 points at 1.3 times the cost of prompt v0, and the \LS{} with prompt v1 was both cheaper than the most engineered \LO{} prompt and 43 points more compliant. Measured per compliant decision, which accounts for the runs that must be redone, every \LS{} variant is cheaper than every \LO{} prompt, including the dual check, the most expensive approach per run; per optimal decision, the \LS{} with prompt v1 cost \$0.0027 against \$0.038 for prompt v2. Hence, the solver replaces most of the prompt engineering that the \LO{} needs, at a lower LLM cost. With prompt v0, 57 of 480 \LS{} runs (12\%) returned no decision because the code failed or the model was infeasible, and the pattern library of prompt v1 cut this to 12.

The \LS{} with prompt v1 nevertheless costs 1.7 times as much as the plain \LO{} prompt, and the difference lies almost entirely in output tokens on the larger, rule-dense problems. On the multi-year portfolios, its code re-types long lists of items from the brief, such as licensing pools, patent families and the patents covering each product feature, and it wrote about 5,300 output tokens per run against 1,100 for the \LO{}; on the coupled negotiations it wrote 3,200 against 1,600. On FTO triage, by contrast, it wrote fewer output tokens than the \LO{} (1,500 versus 1,800) and cost slightly less. Passing these lists to the code as data, rather than having the model copy them, should remove most of the extra cost. The two most expensive approaches pay for their second round. Prompt v2 resends the whole brief for its self-review, which more than doubles the input (17,500 against 7,600 tokens per run), and its per-rule checks triple the output (4,600 against 1,300). The dual check writes two translations, and a third in about one run in eight when they disagree, so it costs about twice as much as prompt v1.

The solver itself adds little time. In the runs of the \LS{} with prompt v1, the median solve took 0.14\,s against 27\,s for the model's reply, and solving accounted for 8\% of the total run time; the longest solve took 66\,s, on a multi-year portfolio. Table~\ref{tab:solver} in Appendix~\ref{app:benchmark} shows why the exact solver matters there: the multi-year portfolios are the only family that needs real search, with up to 964 constraints, up to 42,621 branch-and-bound nodes and 40\,s for HiGHS to prove the optimum, while greedy and local-search heuristics that know every rule reach on average only 78\% and 84\% of it. Every other family solves in under a second, almost always at the root node.

\subsection{Results by use case and rule type}\label{sec:usecase}

The gain differs by use case (Table~\ref{tab:usecase}). On FTO triage, every \LS{} variant was compliant and optimal in every run, while prompt v2 lifted \LO{} compliance from 30\% to 89\% but reached the optimum in only 2\% of runs. On patent portfolios, the hardest family, prompt v2 did not help, whereas each \LS{} variant improved on the last, from 76\% to 98\%. On contract negotiation, including the coupled and real contracts, the \LO{} stayed between 44\% and 53\% with any prompt, whereas the \LS{} reached 91--98\%. All 36 failed runs of the \LS{} with prompt v1 fall on portfolios (24) and negotiations (12).

\begin{table}[t]
\caption{Compliant / optimal runs (\%) by use case on the main benchmark (Luna 6). FTO triage: 32 problems; patent portfolio: 83; contract negotiation: 45. Three runs per problem, except the code-only baseline (one run). Due diligence and matter staffing are reported in Table~\ref{tab:robust}.}
\label{tab:usecase}
\footnotesize
\begin{tabular*}{\textwidth}{@{\extracolsep\fill}lccc}
\toprule
Approach & FTO triage & Patent portfolio & Contract negotiation \\
\midrule
\LO{}, prompt v0 & 30 / 0 & 35 / 1 & 45 / 34 \\
\LO{}, prompt v1 & 40 / 3 & 44 / 0 & 44 / 30 \\
\LO{}, prompt v2 & 89 / 2 & 33 / 1 & 53 / 35 \\
Code only, no solver & 66 / 22 & 48 / 6 & 87 / 76 \\
\LS{}, prompt v0 & 100 / 100 & 76 / 73 & 96 / 96 \\
\LS{}, prompt v1 & 100 / 100 & 90 / 90 & 91 / 91 \\
\LS{}, dual check & 100 / 100 & 98 / 98 & 98 / 98 \\
\botrule
\end{tabular*}
\end{table}

The failures also differ in kind. Table~\ref{tab:rules} gives, for each rule type, the share of runs on problems containing that type in which the returned decision broke at least one rule of the type.

\begin{table}[t]
\caption{Share of runs breaking at least one rule of each type, among runs on problems that contain the type. Only runs that returned a non-empty decision are counted; runs with no or an empty decision are listed in Table~\ref{tab:further}.}
\label{tab:rules}
\footnotesize
\begin{tabular*}{\textwidth}{@{\extracolsep\fill}lccc}
\toprule
Rule type & \begin{tabular}[c]{@{}c@{}}\LO{}\\prompt v0\end{tabular} & \begin{tabular}[c]{@{}c@{}}\LO{}\\prompt v2\end{tabular} & \begin{tabular}[c]{@{}c@{}}\LS{}\\prompt v1\end{tabular} \\
\midrule
If-then rule across terms & 50.9\% & 22.4\% & 0.0\% \\
Dependency between items & 41.3\% & 3.6\% & 0.0\% \\
Product-feature coverage & 25.4\% & 7.1\% & 0.0\% \\
Overlapping patents & 21.1\% & 10.1\% & 0.4\% \\
Budget, including yearly budgets & 14.7\% & 2.1\% & 3.9\% \\
Risk threshold & 13.5\% & 11.3\% & 0.0\% \\
Licensing pool & 13.0\% & 0.0\% & 0.0\% \\
Coverage minimum per area & 13.0\% & 6.8\% & 0.0\% \\
Mandatory item & 11.8\% & 2.1\% & 0.0\% \\
SME-hour cap & 8.0\% & 0.6\% & 0.0\% \\
Counterparty limit & 6.8\% & 2.8\% & 0.0\% \\
Red line & 4.5\% & 3.5\% & 0.0\% \\
\botrule
\end{tabular*}
\end{table}

When prompt v2 returned a decision, its per-rule checks cut most error rates sharply, although it still broke if-then rules across terms in 22\% and the risk threshold in 11\% of the runs that contained them. However, in 182 of 480 runs (38\%) it returned no decision or an empty one; in 156 of these, mostly on the multi-year portfolios, its self-review round found a rule it could not satisfy and emptied the decision, and its first-round answer was compliant in only 1 of them. Hence, the extra checks turned many wrong answers into no answer rather than into compliant ones, which is why its overall compliance rose by only 13 points. The \LS{} broke no rule type in more than 3.9\% of runs.

\subsection{Cost across use cases}\label{sec:cost}

\begin{figure}[t]
\centering
\includegraphics[width=0.9\textwidth]{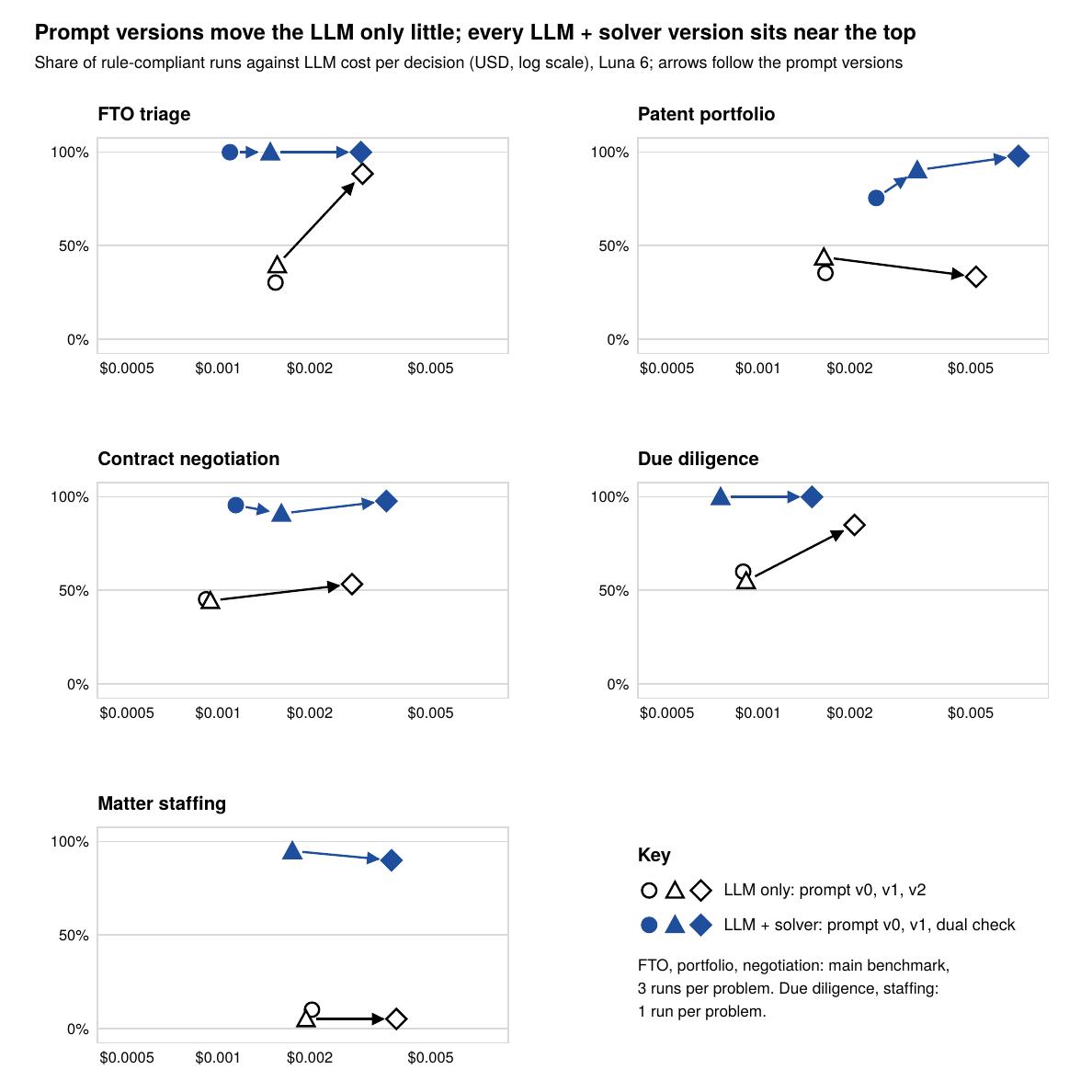}
\caption{Share of rule-compliant runs against LLM cost per decision, by use case (Luna 6). Arrows join the prompt versions of the \LO{} (v0, v1, v2) and of the \LS{} (v0, v1, dual check). FTO triage, patent portfolio and contract negotiation: main benchmark, 160 problems, three runs each; due diligence and matter staffing: 20 problems, one run each.}
\label{fig:scatter}
\end{figure}

Fig.~\ref{fig:scatter} plots, for each use case, the share of rule-compliant runs against the LLM cost per decision for every prompt version of the two approaches. For due diligence and matter staffing, it uses the problems of Section~\ref{sec:robust}, on which the \LS{} is evaluated with prompt v1 and the dual check.

As can be seen from Fig.~\ref{fig:scatter}, the prompt versions of the \LO{} mostly move it to the right, toward higher cost, rather than up; prompt v2 raised compliance substantially only on FTO triage and due diligence. In contrast, every version of the \LS{} sits near the top of each panel, and each step from prompt v0 to prompt v1 to the dual check generally moves it up and to the right, trading cost for the last points of compliance; the one exception is contract negotiation, where prompt v1 was slightly less compliant than prompt v0 (91\% versus 96\%). In 8 of its 12 failed negotiation runs, the pattern library led the model to translate every numbered rule but omit the unnumbered requirement of exactly one option per term, which the plain prompt v0 usually wrote out; the dual check caught these omissions and reached 98\%.

\subsection{Where the solver helps}\label{sec:where}

\begin{figure}[t]
\centering
\includegraphics[width=\textwidth]{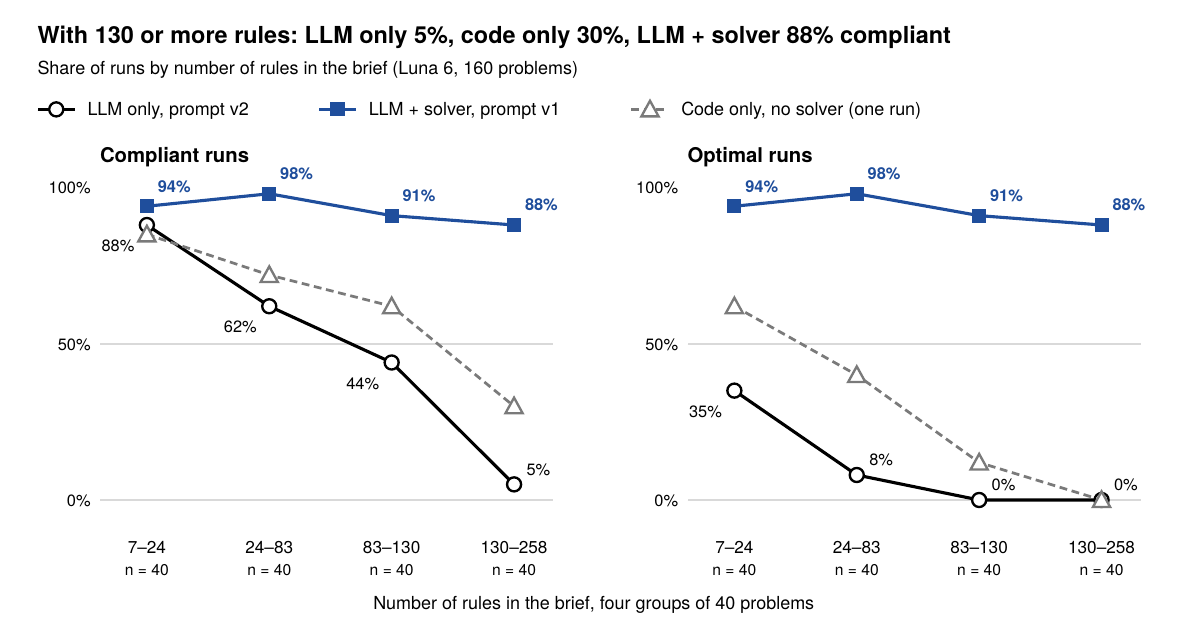}
\caption{Compliant and optimal runs by number of rules in the brief: \LO{} with prompt v2 and \LS{} with prompt v1 (three runs per problem) and the code-only baseline (one run per problem), Luna 6, 160 problems in four groups of 40.}
\label{fig:rules}
\end{figure}

We then asked which properties of a problem drive the gain of the solver. The strongest predictor is the number of rules in the brief, rather than its length or the number of items; long briefs matter mainly because they carry more rules. Fig.~\ref{fig:rules} compares the \LO{} with its most engineered prompt (v2), the code-only baseline and the \LS{} with prompt v1, grouping the 160 problems into four equal groups of 40 by their number of rules.

As can be seen from Fig.~\ref{fig:rules}, on briefs with up to 24 rules the two approaches were almost equally compliant (88\% versus 94\%), and the gain of the solver lay mainly in optimality (35\% versus 94\% of runs optimal). As the number of rules grows, the compliance of the \LO{} falls steadily, to 62\%, 44\% and finally 5\% on briefs with 130 to 258 rules, and that of the code-only baseline from 85\% to 30\%, whereas the \LS{} stays between 88\% and 98\%; its slight decline on the most rule-dense briefs comes mostly from the multi-year portfolios. The group with 130 to 258 rules consists entirely of multi-year portfolios, in which most rules are item-level relationships, such as a continuation that needs its parent, patents licensed together or a product feature that must stay covered. In practice, such relationships come from docketing and licensing data rather than from counsel's brief, so this group shows what happens when that data reaches the model as text. Optimality separates even earlier: the \LO{} reached the optimum in 8\% of runs with 24 to 83 rules and in none beyond. On the largest problems the gap moves from compliance to value: on the problems with 1,200 patents, prompt v2 complied in every run, but its decisions reached on average only 6\% of the optimum. Hence, the solver adds the most where a decision combines many interacting rules or many items, such as multi-year portfolios, coupled negotiations and large FTO triage.

\subsection{Robustness and generalisation}\label{sec:robust}

We then tested the approaches under harder conditions on five sets of 20 problems: impossible briefs, in which one budget or risk limit is set just below what the other rules require, with 10 feasible briefs as controls; paraphrased briefs, rewritten in looser attorney language and given a rule type not seen before; implicit-rule briefs, written in memo style so that one sentence implies several constraints, such as mandatory items defined by an attribute rather than listed by ID; and the due-diligence and matter-staffing use cases of Section~\ref{sec:usecases}, with 60 to 300 contracts and up to 60 matters. Table~\ref{tab:robust} compares six approaches. With 20 problems per set, the uncertainty is wide: the exact 95\% (Clopper--Pearson) interval is 83--100\% for 20 of 20, 68--99\% for 18 of 20 and 62--97\% for 17 of 20, so differences of one to three problems between variants are not significant, whereas the gaps between the \LO{} and the \LS{} in reaching the optimum on paraphrased and implicit-rule briefs, and in compliance on implicit-rule and staffing briefs, are.

\begin{table}[t]
\caption{Robustness and generalisation results (Luna 6, 20 problems per test). LS-self is the \LS{} variant that decides itself when to call the solver. The first four rows give shares of runs on the impossible briefs and their feasible controls; the other rows give counts out of 20 problems.}
\label{tab:robust}
\footnotesize
\begin{tabular*}{\textwidth}{@{\extracolsep\fill}lcccccc}
\toprule
& \multicolumn{3}{c}{\LO{}} & \multicolumn{3}{c}{\LS{}} \\
\cmidrule(lr){2-4}\cmidrule(lr){5-7}
Test & v0 & v1 & v2 & v1 & LS-self & Dual \\
\midrule
Impossible: flagged (\% of runs) & 65 & 78 & 75 & 95 & 95 & 100 \\
Impossible: answered anyway (\%) & 35 & 18 & 15 & 3 & 3 & 0 \\
Impossible: exact smallest fix (\%) & 25 & 30 & 35 & 80 & 25 & 85 \\
False alarms on feasible controls (\%) & 0 & 5 & 10 & 0 & 0 & 0 \\
Paraphrased: compliant / optimal & 9 / 0 & 13 / 1 & 17 / 1 & 20 / 20 & 19 / 19 & 20 / 20 \\
Implicit-rule: compliant / optimal & 6 / 0 & 7 / 0 & 13 / 0 & 20 / 20 & 19 / 19 & 20 / 20 \\
Due diligence: compliant / optimal & 12 / 0 & 11 / 0 & 17 / 0 & 20 / 20 & 20 / 20 & 20 / 20 \\
Matter staffing: compliant / optimal & 2 / 0 & 1 / 0 & 1 / 1 & 19 / 19 & 18 / 18 & 18 / 18 \\
\botrule
\end{tabular*}
\end{table}

Four results stand out. First, faced with an impossible brief, the \LO{} returned a decision anyway in 35\% of runs with prompt v0 and in 15\% with prompt v2, which necessarily breaks a rule without saying so. The \LS{} flagged 95\% of impossible briefs, named the tightened limit among the conflicting rules in 80\% of runs, and proposed the exact smallest change that makes the brief feasible in 80\%; the dual check flagged all of them and found the exact fix in 85\%. Second, neither looser wording, an unseen rule type nor implicit rules reduced the compliance of the \LS{}, which reached the optimum in all paraphrased and implicit-rule briefs, whereas the \LO{} reached it in at most 1 of 20 with any prompt. Third, the due-diligence and matter-staffing use cases reproduce the main result: prompt v2 raised \LO{} compliance on due diligence to 17 of 20 but never reached the optimum, and on matter staffing it met every rule in only 1 of 20 runs, against 18 or 19 for the \LS{}. Fourth, the variant that decides itself when to call the solver flagged as many impossible briefs as the fixed order but rarely asked for the fix (25\%), which agrees with the finding of OptiMUS that a fixed pipeline is more reliable \citep{ahmaditeshnizi2024optimus}. All approaches cost between \$0.0007 and \$0.004 per decision.

\section{Discussion}\label{sec:discussion}

In this section, we relate our results to prior findings on formalisation, address two critiques that apply to benchmarks like ours, and discuss their implications for deployment cost and professional oversight. Our results differ from studies in which formalising did not beat direct answers on real-life constraint problems \citep{amonkar2026reality}, and three features of legal allocation explain the difference. First, every brief carries an explicit data table and numeric limits, so the hard part is search over many interacting rules, which the rule-level analysis above shows LLMs do poorly; calendar and trip planning in \citet{amonkar2026reality} hinge instead on loosely stated requirements. Second, the \LS{} writes its model through a small pattern library and a fixed tool order, which removes much of the free-form code that \citet{amonkar2026reality} identify as the main source of formaliser errors, consistent with the finding of OptiMUS \citep{ahmaditeshnizi2024optimus}. Third, we score optimality and consistency as well as feasibility, and these are what a solver guarantees. Our failures nevertheless match those of \citet{amonkar2026reality} and \citet{refai2025peering}: the remaining errors of the \LS{} are omitted or misread rules, not solver errors.

Two further critiques apply to benchmarks like ours. Added constraints can degrade both approaches \citep{huang2026planner}; the paraphrased briefs of Section~\ref{sec:robust} add a rule type not seen before, and the compliance of the \LS{} did not change. Benchmarks in which each sentence maps to one constraint may overstate formalisers \citep{jiang2026higher}; the implicit-rule briefs address this directly, and the \LS{} met every rule and reached the optimum on all 20 of them. Taken together, these results support the view that LLMs are best used to build and translate models for sound external solvers rather than to search themselves \citep{kambhampati2024position}.

Our results also bear on the cost of deploying either approach. Prompt engineering is the usual way to make the \LO{} more reliable, but each step we tried cost more tokens, the most elaborate one turned a third of its answers into empty decisions, and none reached the optimum. In contrast, the solver makes optimality and the enforcement of every written rule properties of the tool rather than of the prompt. This suggests that the remaining engineering effort belongs in one well-defined task, transcribing the rules correctly, which the dual check makes visible whenever two translations disagree.

Finally, the division of labour fits the professional duties that govern lawyers' use of generative AI. Guidance from the American Bar Association applies the existing duties of competence, confidentiality, communication and supervision to such tools and expects lawyers to review the accuracy of AI output \citep{aba2024opinion512}, and independent evaluations of commercial legal AI tools have found accuracy claims overstated \citep{magesh2025hallucination}. In the \LS{}, review has a definite object: each constraint traces to a sentence of the brief, so counsel can confirm the translated rules one by one, while the solver guarantees that the decision follows from them.

\section{Conclusion and future work}\label{sec:conclusion}

In this paper, we compared the \LO{} with an \LS{} that uses a numerical solver as a tool on five legal allocation problems: FTO triage, patent portfolio optimisation, contract negotiation, due-diligence triage and matter staffing. As expected, the \LS{} made decisions that were compliant in 93\% of runs against at most 53\% for the \LO{}, optimal in 93\% against at most 21\%, and consistent across three runs on 82\% of problems against at most 35\%. Optimising the \LO{} prompt raised its compliance by 13 points at 2.9 times the cost and did not improve optimality, whereas adding the solver with an untuned prompt raised compliance by 49 points at 1.3 times the cost, and a code-only baseline showed that most of the gain comes from the solver rather than from code execution. The gap grows with the number of rules in the brief: with 24 to 83 rules, the best \LO{} prompt complied in 62\% of runs and reached the optimum in 8\%, against 98\% for the \LS{}. A dual check that solves two independent translations reached 97--98\% on all three measures. The advantage held on impossible, paraphrased and implicit-rule briefs and on due diligence and staffing, and the \LS{} flagged 95\% of impossible briefs and proposed the exact smallest fix in most of them. These results address the two conditions for wider enterprise adoption of AI in legal work identified in Section~\ref{sec:intro}: decisions that can be trusted, and a defined oversight role in which the lawyer reviews the rules rather than the search. To the best of our knowledge, this is the first such comparison on legal allocation problems with proven optima.

The remaining errors of the \LS{} come from rules the model omits or misreads, which makes extracting rules from real legal text the next challenge. Moving forward, we see three directions. First, the \LS{} can be deployed to save either human effort or LLM cost: it can take over the search that attorneys now do by hand in triage, pruning and staffing, or it can let a legal team replace a large, heavily prompted model with a smaller and cheaper one, since the solver rather than the model carries the optimisation. Second, the approach extends beyond the five use cases studied here to any legal decision that allocates a budget under hard rules, such as litigation budgeting across matters, outside-counsel panel allocation, deadline and docket scheduling, licensing-portfolio decisions and the selection of compliance controls. Third, open-weight models, fine-tuned with parameter-efficient adapters on verified translations, could enable on-premise use for confidential matters, lower cost per decision and smaller models that still translate rules reliably. In future work, we will pursue these three directions, extend the evaluation to attorney-annotated contracts, pass item lists to the formulation code as data, and develop checks that detect omitted rules.

\backmatter

\section*{Data availability}
All 270 problems, their gold models and optimality certificates, every model response and score, and the scripts that produced each table and figure are kept in one repository, together with a dataset card and a reproduction guide; a single script re-solves every gold model, re-scores the stored responses without calling a model, and recomputes the headline numbers. The repository will be released publicly. Contract text derived from CUAD remains under the CC BY 4.0 licence.

\begin{appendices}

\section{Benchmark details}\label{app:benchmark}

This appendix describes the problems of the benchmark and how they were built (Table~\ref{tab:families}), gives further results per approach (Table~\ref{tab:further}), and reports the size and solve time of the gold models (Table~\ref{tab:solver}).

\begin{table}[h]
\caption{Problems of the main benchmark by use case and family.}
\label{tab:families}
\footnotesize
\begin{tabular*}{\textwidth}{@{\extracolsep\fill}lllcl}
\toprule
Use case & Problem family & Size & Problems & Source \\
\midrule
FTO triage & Basic & 40 and 150 patents & 8 & Generated \\
FTO triage & Size scaling & 300, 600, 1,200 patents & 24 & Generated \\
Portfolio & Basic & 40 and 150 patents & 8 & Generated \\
Portfolio & Size scaling & 300, 600, 1,200 patents & 15 & Generated \\
Portfolio & Multi-year & 300/600 patents, 3 years & 60 & Generated \\
Negotiation & Basic & 8 and 20 terms & 8 & Generated \\
Negotiation & Coupled & 20 and 40 terms & 30 & Generated \\
Negotiation & Real contracts & 8 terms & 7 & CUAD clauses \\
\botrule
\end{tabular*}
\end{table}

\paragraph{Generated problems.} Values, costs and rules are random but structured as in practice. Each problem is rendered as plain English: a candidate or option table followed by the rules. Structured portfolios tie value to cost so that a value-per-cost ranking is misleading. Coupled negotiations make the more valuable option riskier and less likely to close, and set the risk ceiling halfway between the safest compliant deal and the uncapped optimum, so that it binds.

\paragraph{Real contracts.} Each real-contract problem uses clause text from a commercial agreement filed with the SEC, taken from CUAD v1 (510 contracts, CC BY 4.0) \citep{hendrycks2021cuad}. The clause as drafted is option a; options b and c and the playbook rules were drafted with AI assistance acting as counsel and reviewed against the full clause text.

\paragraph{Baselines.} Each problem also records three heuristics run on the gold model: a greedy pass, LP-relaxation rounding and local search, plus a rule-aware greedy for structured portfolios. They show how hard the optimisation is when the rules are already known exactly.

\paragraph{Robustness and generalisation sets.} The due-diligence problems (20, with 60, 150 and 300 contracts), the matter-staffing problems (20, with $8\times12$, $15\times30$ and $25\times60$ attorneys and matters), the impossible briefs (20, plus 10 feasible controls), the paraphrased briefs (20) and the implicit-rule briefs (20) were built and certified in the same way. With the 160 benchmark problems, the dataset holds 270 problems.

\begin{table}[h]
\caption{Further results per approach on the main benchmark (Luna 6, 160 problems, 480 runs per approach). Mean \% of optimum counts a non-compliant answer as 0. LO: \LO{}; LS: \LS{}; v0--v2: prompt versions; dual: dual check.}
\label{tab:further}
\footnotesize
\begin{tabular*}{\textwidth}{@{\extracolsep\fill}lccccc}
\toprule
Approach & \begin{tabular}[c]{@{}c@{}}Mean \%\\of optimum\end{tabular} & \begin{tabular}[c]{@{}c@{}}Compliant answers'\\mean \% of opt.\end{tabular} & \begin{tabular}[c]{@{}c@{}}Output tokens\\per run\end{tabular} & \begin{tabular}[c]{@{}c@{}}Seconds\\per run\end{tabular} & \begin{tabular}[c]{@{}c@{}}No or empty\\decision\end{tabular} \\
\midrule
LO v0 & 23.2 & 62.6 & 1,300 & 19 & 8 \\
LO v1 & 23.8 & 55.3 & 1,300 & 19 & 24 \\
LO v2 & 27.4 & 54.8 & 4,600 & 57 & 182 \\
LS v0 & 85.0 & 98.8 & 2,000 & 22 & 57 \\
LS v1 & 92.5 & 100.0 & 3,200 & 34 & 12 \\
LS dual & 98.3 & 100.0 & 6,600 & 71 & 2 \\
\botrule
\end{tabular*}
\end{table}

\begin{sidewaystable}
\caption{Size and solve time of the gold models by family (main benchmark, due diligence and staffing; 200 problems). Variables include auxiliary indicators for family costs and pair bonuses. Times and node counts were recorded when each problem was certified; one node means the problem was solved at the root. The heuristics run on the gold model, so they know every rule exactly; they are reported for the families of the main benchmark.}
\label{tab:solver}
\footnotesize
\begin{tabular*}{\textheight}{@{\extracolsep\fill}lccccccc}
\toprule
Family & \begin{tabular}[c]{@{}c@{}}Prob-\\lems\end{tabular} & \begin{tabular}[c]{@{}c@{}}Vari-\\ables\end{tabular} & \begin{tabular}[c]{@{}c@{}}Constr-\\aints\end{tabular} & \begin{tabular}[c]{@{}c@{}}HiGHS time (s)\\median / max\end{tabular} & \begin{tabular}[c]{@{}c@{}}B\&B nodes\\median / max\end{tabular} & \begin{tabular}[c]{@{}c@{}}CP-SAT proof\\within 60\,s\end{tabular} & \begin{tabular}[c]{@{}c@{}}Greedy / local\\\% of optimum\end{tabular} \\
\midrule
FTO, 40--150 patents & 8 & 40--150 & 13--21 & 0.01 / 0.04 & 1 / 1 & 8 of 8 & 82 / 100 \\
FTO, 300--1,200 patents & 24 & 300--1,200 & 31--91 & 0.10 / 0.76 & 1 / 1 & 22 of 24 & 92 / 99 \\
Portfolio, 40--150 patents & 8 & 40--150 & 13--19 & 0.01 / 0.03 & 1 / 1 & 8 of 8 & 95 / 100 \\
Portfolio, 300--1,200 patents & 15 & 300--1,200 & 29--89 & 0.09 / 0.41 & 1 / 1 & 12 of 15 & 94 / 99 \\
Portfolio, multi-year, 300--600 & 60 & 362--724 & 486--964 & 2.24 / 40.4 & 108 / 42,621 & 4 of 60 & 78 / 84 \\
Negotiation, basic and real & 15 & 24--60 & 13--51 & 0.002 / 0.01 & 0 / 1 & 15 of 15 & 99 / 100 \\
Negotiation, coupled, 20--40 terms & 30 & 70--140 & 76--152 & 0.007 / 0.02 & 1 / 1 & 30 of 30 & 98 / 100 \\
Due diligence, 60--300 contracts & 20 & 60--300 & 11--36 & 0.02 / 0.04 & 1 / 1 & 20 of 20 & -- \\
Matter staffing, 96--1,500 options & 20 & 96--1,500 & 25--118 & 0.06 / 0.51 & 1 / 1 & 15 of 20 & -- \\
\botrule
\end{tabular*}
\end{sidewaystable}

\end{appendices}

\bibliography{references}

\end{document}